%% file: master.tex
\ifdefined\XeTeXgenerateactualtext\XeTeXgenerateactualtext=1 \fi
\documentclass[12pt]{article}
\usepackage[utf8]{inputenc}
\usepackage[T1]{fontenc}
\usepackage{textcomp}
\usepackage{newtxtext}
\usepackage[letterpaper,margin=1in]{geometry}
\usepackage{microtype}
\usepackage[numbers,sort&compress]{natbib}
\usepackage{graphicx,booktabs,tabularx,multirow,amsmath,amssymb,setspace,caption,float,xcolor}
\usepackage[hidelinks]{hyperref}
\usepackage{fancyhdr}
\usepackage{fvextra}
\RecustomVerbatimEnvironment{verbatim}{Verbatim}{breaklines,breaksymbolleft={},breakindent=2ex,fontsize=\small,baselinestretch=1,frame=single,framesep=6pt}


\usepackage{pdfpages}
\AtEndDocument{\clearpage\includepdf[pages=-,pagecommand={\thispagestyle{empty}}]{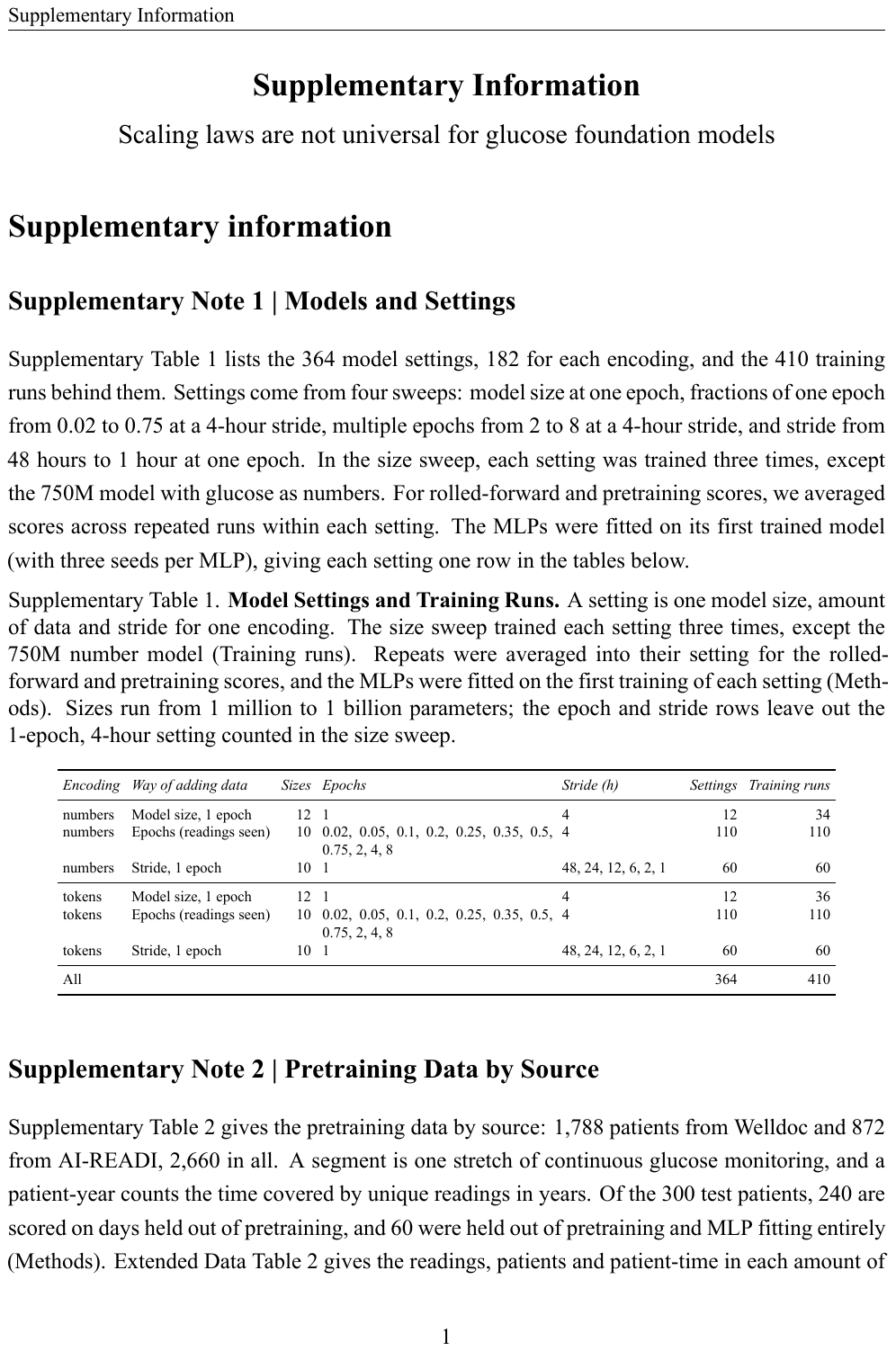}}
\DeclareUnicodeCharacter{03B2}{\ensuremath{\beta}}
\DeclareUnicodeCharacter{03B1}{\ensuremath{\alpha}}
\DeclareUnicodeCharacter{2248}{\ensuremath{\approx}}
\DeclareUnicodeCharacter{2021}{\ddag}
\DeclareUnicodeCharacter{2264}{\ensuremath{\leq}}
\DeclareUnicodeCharacter{2265}{\ensuremath{\geq}}
\usepackage{adjustbox}
\usepackage{array}
\usepackage{url}
\setcitestyle{super,open={},close={}}
\graphicspath{{./}}
\title{Scaling laws are not universal for glucose foundation models}
\author{\parbox{\textwidth}{\centering Junjie Luo\textsuperscript{1}, Xuzhe Zhi\textsuperscript{1}, Rui Han\textsuperscript{2}, Abhimanyu Kumbara\textsuperscript{2}, Anand K. Iyer\textsuperscript{2}, Mansur E. Shomali\textsuperscript{2}, Ritu Agarwal\textsuperscript{1} and Guodong Gordon Gao\textsuperscript{1*}\\[0.6em]{\small \textsuperscript{1}Carey Business School, Johns Hopkins University, Baltimore, MD, USA}\\ {\small \textsuperscript{2}Welldoc, Inc., Columbia, MD, USA}\\ {\small \textsuperscript{*}Corresponding author: Guodong Gordon Gao; gordon.gao@jhu.edu}}}
\date{}

\begin{document}
\maketitle

\input{sections/t00_front}

\input{sections/t01_introduction}

\input{sections/t02_results}

\input{sections/t03_discussion}

\input{sections/t04_methods}

\bibliographystyle{unsrtnat}
\bibliography{reference}
\section*{Acknowledgements}
We thank the Discovery high-performance computing clusters at Johns Hopkins University for the computing resources used in this study. This work received no specific funding.

\section*{Author contributions}
J.L. led the study, designed and ran the experiments, analyzed the results and drafted the manuscript. X.Z. built the evaluation benchmark, ran experiments and analysis, and edited the manuscript. R.H. preprocessed the data and contributed to the analysis. A.K. and A.K.I. extracted the data and edited the manuscript. M.E.S. provided clinical insight. R.A. and G.G.G. supervised the study and revised the manuscript. All authors approved the final manuscript.

\section*{Competing interests}
R.H., A.K., A.K.I. and M.E.S. are employees of Welldoc, Inc. The other authors declare no competing interests.

\clearpage
\appendix
\input{appendices/t21_extended-data}

\end{document}

%% file: sections/t00_front.tex
\begin{abstract}
Foundation model builders use scaling laws measured on training loss to plan data and compute. However, glucose foundation models learn from limited continuous glucose monitoring data, so we do not know whether scale improves their downstream tasks. Here we trained 364 models on 57.5 million glucose readings from 2,660 patients, varying size, new readings, epochs, stride and encoding (numbers or tokens), and tested forecasting and six downstream tasks. From 1 million to 1 billion parameters, we found a larger model rarely helped, but more new data often did. With ten times more new readings, number-reading models' forecast error fell 7.4\% 5 minutes ahead but only 1.1\% 2 hours ahead. For downstream prediction, new readings improved age-group prediction but barely changed next-day time-in-range prediction. Reusing readings through more epochs or a finer stride mostly helped less than new readings. Builders of glucose foundation models should test scale task by task.
\end{abstract}

%% file: sections/t01_introduction.tex
\section{Introduction}
Foundation model builders use scaling laws to predict performance gains from larger models or more data before training. In language models, the loss on held-out text falls as a power law in model size, data size and compute \citep{kaplan2020scalinglawsneurallanguage}, and similar laws appear for images \citep{henighan2020scalinglawsautoregressivegenerative,Alabdulmohsin_2022,Cherti_2023}, video \citep{henighan2020scalinglawsautoregressivegenerative,yin2024precisescalinglawsvideo} and mathematics \citep{henighan2020scalinglawsautoregressivegenerative}. Researchers then used that form to divide fixed compute budgets between model size and training data \citep{hoffmann2022trainingcomputeoptimallargelanguage}. Studies now fit such laws to chemistry models \citep{Frey_2023}, network-biology models \citep{Chen_2026} and wearable-sensor models \citep{narayanswamy2024scalingwearablefoundationmodels}.

Continuous glucose monitors (CGMs) record a person's glucose throughout the day and guide diabetes care \citep{Battelino_2019}. Researchers now train foundation models on these records: large networks pretrained once on broad data and reused for many tasks \citep{Lutsker_2026,Luo_2025,Lu_2025}. The models keep growing, but glucose data grow more slowly: each reading requires someone to wear a sensor for days or weeks. With limited data, a builder can use a larger network, collect more new readings or reuse existing ones. The builder must also pick how the model represents each glucose value \citep{ansari2024chronoslearninglanguagetime,Gruver_2023,das2024decoderonlyfoundationmodeltimeseries}. Each choice needs a measure of the model's gain.

Scaling laws are usually measured on the pretraining loss, not on the tasks a model is used for \citep{kaplan2020scalinglawsneurallanguage,hoffmann2022trainingcomputeoptimallargelanguage}. We therefore ask whether a lower pretraining loss also means a better forecast, next-day prediction or patient-trait prediction. A law fitted to the loss therefore cannot tell us which uses will improve with scale. For glucose models, the evidence is thin: one study compared model sizes from 0.8 to 10 million parameters \citep{Lu_2025}. To our knowledge, no study has measured how much model size, new readings, reuse and encoding each improve each task.

Related fields offer guidance but disagree on how much scale helps. Foundation models for wearable sensors improve with compute, data and model size, but the gains slow \citep{narayanswamy2024scalingwearablefoundationmodels}. Scaling laws have also been fitted for wearable activity recognition \citep{hoddes2025scalinglawswearablehuman} and for time-series foundation models \citep{yao2025neuralscalinglawstime}. Electrocardiogram models do not always gain from larger models or more pretraining data \citep{li2026electrocardiogrammodelsscale}, and a heart-signal model pretrained on 1.7 million people sometimes worsened slightly with size \citep{Gu_2026}. In single-cell biology, performance stops improving with only a fraction of the available pretraining data \citep{DenAdel_2026}. Forecasting studies also differ: one argues that more data helps but larger models may not \citep{Shi_2024}, while another reports that decoder-only time-series models scale like language models \citep{edwards2025scalinglawslargetimeseriesmodels}. Data reuse gives mixed results: language models benefit less from each repetition \citep{Muennighoff_2023}, and some repetition hurts far more than expected \citep{hernandez2022scalinglawsinterpretabilitylearning}.

These mixed results leave four questions for builders of glucose models. First, which tasks improve with more new readings, and which with a larger model? Second, can builders reuse existing readings instead of collecting new ones? Readings can be reused by training on them again or spacing training windows more closely so they overlap more. Third, do the gains hold for patients the model has never seen in pretraining? Fourth, does it matter whether the model reads glucose as numbers or as tokens? We answer these questions using task errors.

Here we train 364 foundation models, from 1 million to 1 billion parameters, on CGM data from 2,660 patients. Each is a decoder-only transformer trained from scratch to predict the next reading, given as a number or as a token. The CGM data hold 57.5 million unique 5-minute readings over 547 patient-years. In one pass at the reference 4-hour stride, a model sees 10 million to 511 million readings, exceeding the unique count because readings appear in several overlapping windows. We increase the data seen by using more data in one pass, repeating the pass (an epoch), or spacing windows more closely (a shorter stride). We extend each next-step forecast from 5 minutes to 2 hours ahead by feeding predictions back as inputs. We also freeze each model and fit a small multilayer perceptron (MLP) on its hidden state per target: direct forecasts 5 minutes to 2 hours ahead, next-day glucose and patient traits. We score every prediction on the two patient groups of the FairGlucose benchmark \citep{luo2026fairglucose}. In-distribution (Test-ID) patients were in pretraining, but their test days were held out. Out-of-distribution (Test-OD) patients were never in pretraining.

More new readings help most on 5-minute forecasts and age group, and least on 2-hour forecasts and next-day glucose. For number models, ten times more new readings lower direct-forecast error by 7.4 percent at 5 minutes but only 1.1 percent at 2 hours. A larger model raises the error more often than it lowers it. Reusing readings helps less than collecting new ones. Test-OD patients have higher error than Test-ID patients at every horizon, and scaling up does not close this gap in general. Whether numbers or tokens work better depends on the forecast horizon. Builders should test scale task by task within our tested range.

%% file: sections/t02_results.tex
\section{Results}

\subsection{Pretraining 364 glucose foundation models across four scaling sweeps}
\begin{figure}[!tp]
\centering
\includegraphics[width=\linewidth,height=.8\textheight,keepaspectratio]{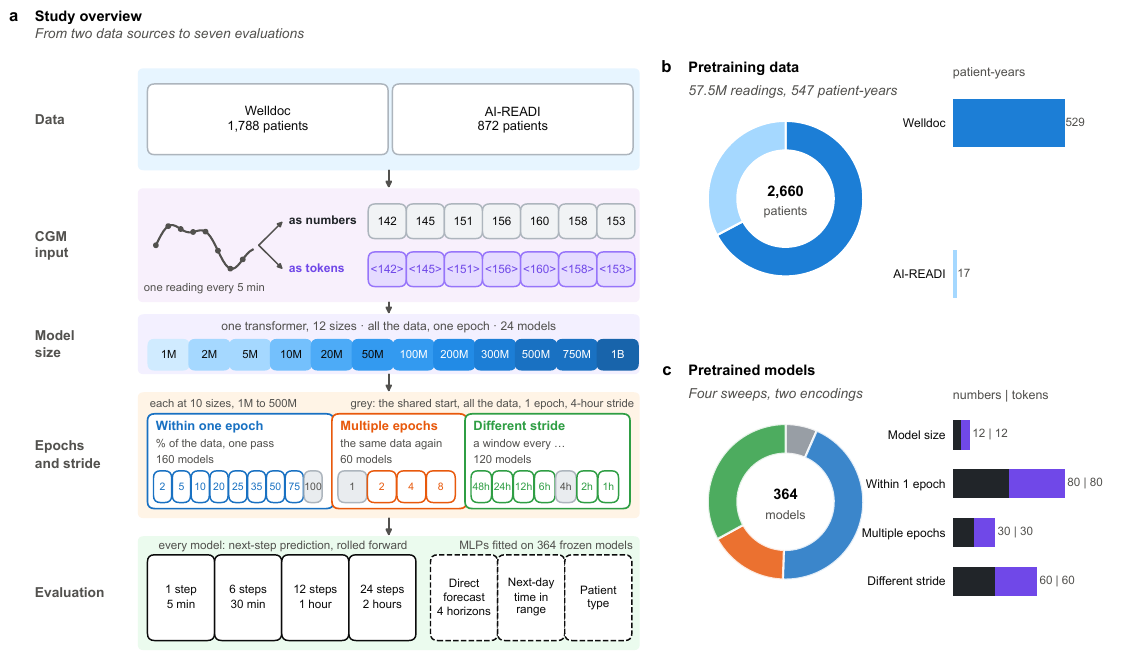}
\caption{\textbf{Study Design and the Pretrained Models.} a, Study layers: the data, continuous glucose monitoring (CGM); the input, numbers or tokens (the trace and values are a drawn example); model sizes; epoch and stride options; and evaluations (solid boxes, next-step prediction rolled forward 1, 6, 12 and 24 steps; dashed boxes, three kinds of MLP fitted on frozen models, which stay frozen). b, Patients (donut) and patient-years (bars) per source. c, Pretrained models per sweep (donut) and by encoding (bars).}
\label{fig:q00}
\end{figure}

We trained 364 glucose foundation models to test scaling across tasks. We also asked whether reused readings can replace new ones, whether scale closes the gap between Test-ID and Test-OD patients, and which encoding works better. Pretraining used glucose from 2,660 patients in two sources: 1,788 from Welldoc and 872 from AI-READI \cite{AIREADI_2024}. This gave 57.5 million unique 5-minute readings and 547 patient-years (Fig. \ref{fig:q00} and Extended Data Table 1). We encoded glucose for the models either as numbers or as tokens (each reading mapped to an integer symbol from 11 to 400). We trained 182 number models and 182 token models in 12 sizes from 1 million to 1 billion parameters. Four sweeps each varied one factor: the model size at one epoch (one pass over the data), the part of one epoch seen (new readings), the number of epochs, and the stride size (how many hours apart two training windows start). At the reference stride of 4 hours, one epoch covers every patient. It gives 511 million readings seen, because each reading falls in several overlapping windows. Past one epoch, the readings seen grow while the patient-time stays at about 547 patient-years (Extended Data Table 2).

We kept all 364 pretrained models frozen and used them in three ways. In the rolled-forward forecast, each model predicted the next 5-minute reading and fed each forecast back as input to reach 30 minutes, 1 hour and 2 hours ahead. For the direct forecast, we fitted one small multilayer perceptron (MLP) on each frozen model for each horizon. We fitted the same kind of MLP for six downstream predictions: the next day's time below, in and above range, and the patient's age group, gender and diabetes type. We evaluated every model on 300 patients: 240 Test-ID patients, whose test days were held out of pretraining, and 60 Test-OD patients, who were never in pretraining. We report changes with 95\% intervals. The model interval comes from resampling the models, and the patient interval from resampling the patients.

\subsection{Scaling laws fit short-horizon forecasts better than long-horizon ones}
At each horizon, we fitted one scaling law that relates the forecast error to model size and unique readings. The fit used models trained up to one epoch (Extended Data Table 3). For number models, the law explained 57\% of the variation at the 5-minute horizon but 32\% at the 2-hour horizon. For token models, it explained 83\% at 5 minutes but none at 2 hours. For number models, the size exponent was below 0.01 at every horizon, so model size added almost nothing to the fit. To test prediction, we fitted the same functional form to models trained on up to 20\% of one epoch, using readings seen as the data measure. We then used it to predict the error of each model size after one full epoch. The mean absolute percent error of these predictions was 4.1\% or less at every horizon for both encodings (Methods).

\begin{figure}[!tp]
\centering
\includegraphics[width=\linewidth,height=.8\textheight,keepaspectratio]{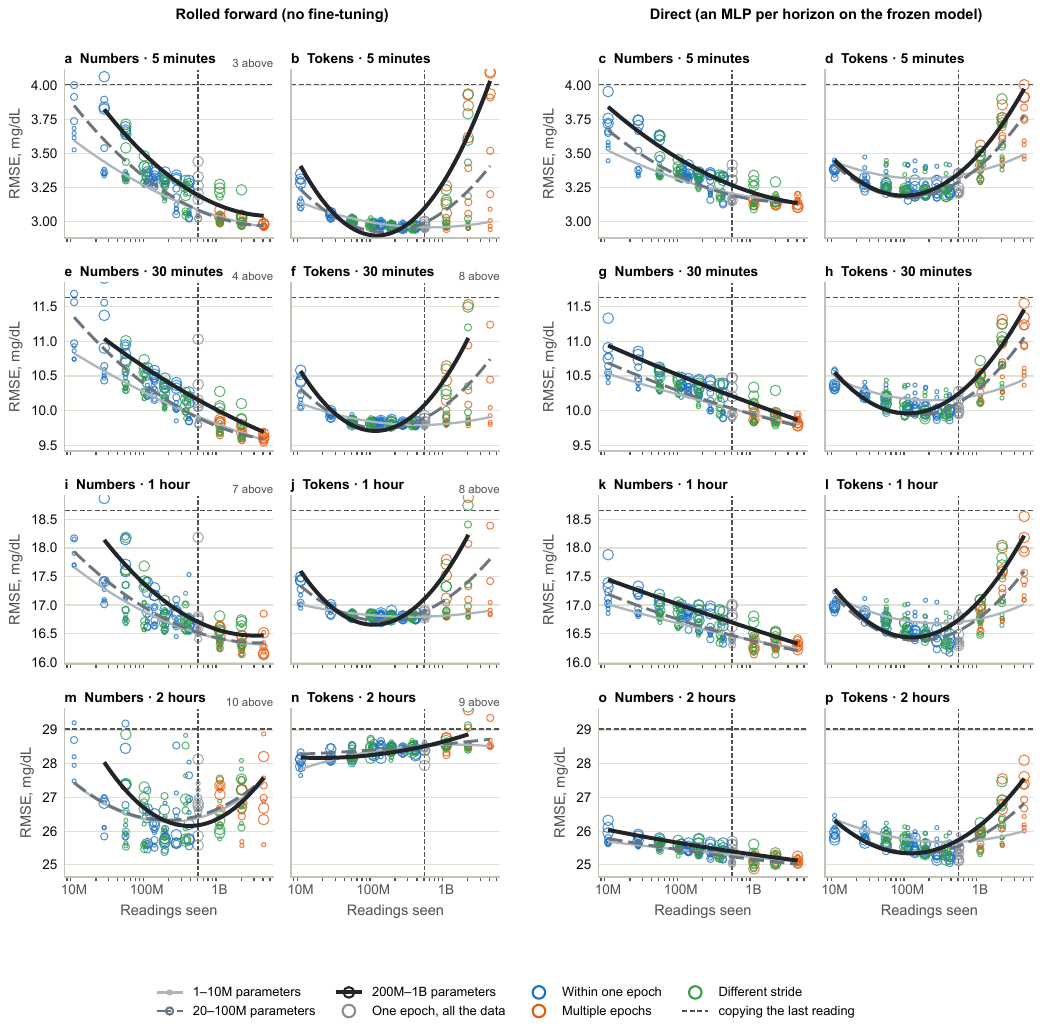}
\caption{\textbf{Forecast Error Against Readings Seen, Rolled Forward and Direct.} Root mean squared error (RMSE) of the forecast against readings seen in pretraining; 364 models, 300 patients (Methods). Left two columns, rolled forward by the pretrained model; right two, direct, a small MLP per horizon on the frozen model; rows, 5 minutes to 2 hours ahead. Open circles, one model, area by model size: grey, one epoch; blue, within one epoch; orange, multiple epochs; green, different strides. Lines, a smooth trend per size band. Dashed vertical, one epoch; dashed horizontal, copying the last reading.}
\label{fig:forecast}
\end{figure}

In the rolled-forward forecast, new readings helped the 5-minute forecast more than the 2-hour forecast. Ten times more new readings lowered the rolled-forward error of number models by 13.3\% at 5 minutes (model interval -16.3 to -10.9). At 2 hours, the fall was 8.3\% (-13.3 to -4.1). For number models, the median 2-hour error fell from 29.8 mg/dL after training on 10 million glucose readings to 26.0 after 102 million (Fig. \ref{fig:forecast}).

\begin{figure}[!tp]
\centering
\includegraphics[width=\linewidth,height=.8\textheight,keepaspectratio]{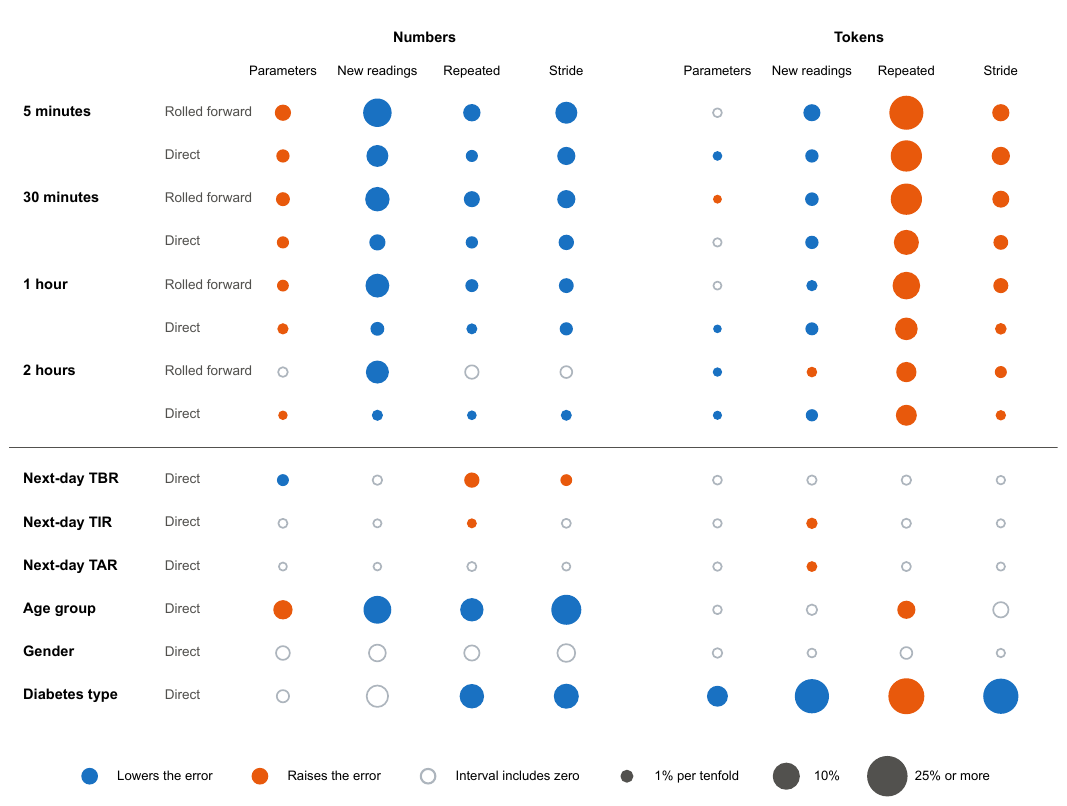}
\caption{\textbf{Error Change per Tenfold, Task by Task.} Each dot, the percent change in error per tenfold more parameters, new readings, repeated readings or a finer stride (columns), for glucose as numbers (left) and tokens (right); 364 models, 300 patients (Methods). Rows, the forecast at 5 minutes to 2 hours, rolled forward or direct, then six downstream predictions (TBR, TIR, TAR: the next day's time below, in and above range). Blue, error falls; orange, it rises; hollow grey, 95\% interval includes zero (Methods); area, size of the change.}
\label{fig:figurecandidate}
\end{figure}

For direct forecasts of number models, new readings lowered error by a far larger percentage at short horizons (Figs. \ref{fig:forecast} and \ref{fig:figurecandidate}). Ten times more new readings lowered the direct-forecast error by 7.4\% at 5 minutes (patient interval -8.7 to -6.2) but by only 1.1\% at 2 hours (-1.4 to -0.8). The 30-minute and 1-hour gains fell in between. For models that saw from 100 million readings to one full epoch, the median direct-forecast error was 3.3 mg/dL at 5 minutes and 25.4 at 2 hours. A model that copies the last reading had errors of 4.0 and 29.0. The 2-hour gain was about a seventh of the 5-minute gain, but its interval excluded zero.

\subsection{Downstream gains depend on the task}
\begin{figure}[!tp]
\centering
\includegraphics[width=\linewidth,height=.8\textheight,keepaspectratio]{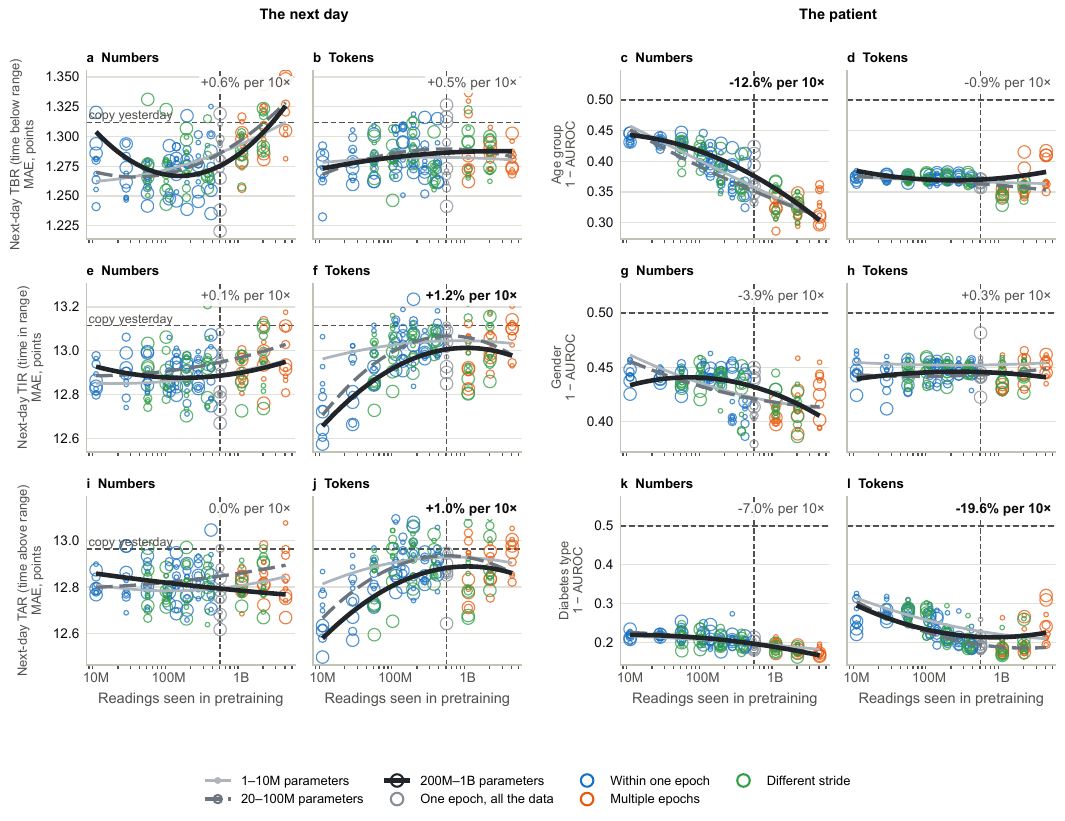}
\caption{\textbf{Downstream Error Against Readings Seen, by Model Size.} Error of a small MLP on each frozen model against readings seen in pretraining; 364 models, 300 patients (Methods). Left, glucose as numbers; right, as tokens. Rows, the next day's time below, in and above range (absolute error, points) and the patient's age group, gender and diabetes type (1 minus the area under the ROC curve). Marks and lines as in Fig. 2; dashed horizontal, copying the input day's value (range rows) or chance at 0.5 (patient rows). Corners, percent change in error per tenfold more readings seen within one epoch; bold, the 95\% interval excluded zero (Methods).}
\label{fig:downstream}
\end{figure}

More new readings did not improve the next-day range predictions of number models. They raised the error for time in range and time above range in token models (Fig. \ref{fig:downstream}). For the next day's time in range, ten times more new readings changed the error by +0.1\% for number models (patient interval -0.3 to +0.7) and by +1.2\% for token models (+0.7 to +1.8). The median error was 12.9 percentage points for number models and 13.0 for token models. A model that copies the input day's time in range had an error of 13.1 percentage points. For number models, the intervals for time below range (+0.6\%, -0.3 to +1.5) and time above range (0.0\%, -0.5 to +0.4) included zero. For token models, the error for time above range rose by 1.0\% (+0.5 to +1.5).

\enlargethispage{\baselineskip}
Among patient traits, more new readings improved age-group prediction in number models and diabetes-type prediction in token models (Fig. \ref{fig:downstream}). The intervals for gender prediction included zero. We measured the error for each patient trait as 1 minus the AUROC. For age-group prediction, ten times more new readings lowered number-model error by 12.6\% (patient interval -17.2 to -7.6), and the median error across all 182 number-model settings was 0.378. For diabetes-type prediction, ten times more new readings lowered the error of token models by 19.6\% (-26.5 to -13.7). The 7.0\% fall for number models had an interval that included zero (-14.0 to +0.2). For gender prediction, the change was -3.9\% for number models (-9.1 to +1.7) and +0.3\% for token models (-3.0 to +3.7). We fitted the MLPs on most of the test patients, so the trait gains may not carry over to patients the MLPs have never seen.

\subsection{New readings lower error most often}
A larger model raised the error more often than it lowered it (Fig. \ref{fig:figurecandidate}). We compared four ways of scaling (model size, new readings, epochs and stride) on 28 rows, one per task and encoding. The 14 tasks are the rolled-forward and direct forecasts at four horizons and the six downstream predictions. We counted only rows whose 95\% interval excluded zero. Ten times more parameters lowered the error in 6 of the 28 rows and raised it in 9. Five of the 6 rows with lower error were for token models. New readings lowered the error in 17 rows and raised it in 3. More epochs lowered the error in 9 rows and raised it in 12. A finer stride lowered it in 10 and raised it in 9. So no way of scaling lowered the error in every row. We suggest adding new readings before making the model larger.

\subsection{Reuse mostly does not replace new readings for forecasts}
\begin{figure}[!tp]
\centering
\includegraphics[width=\linewidth,height=.8\textheight,keepaspectratio]{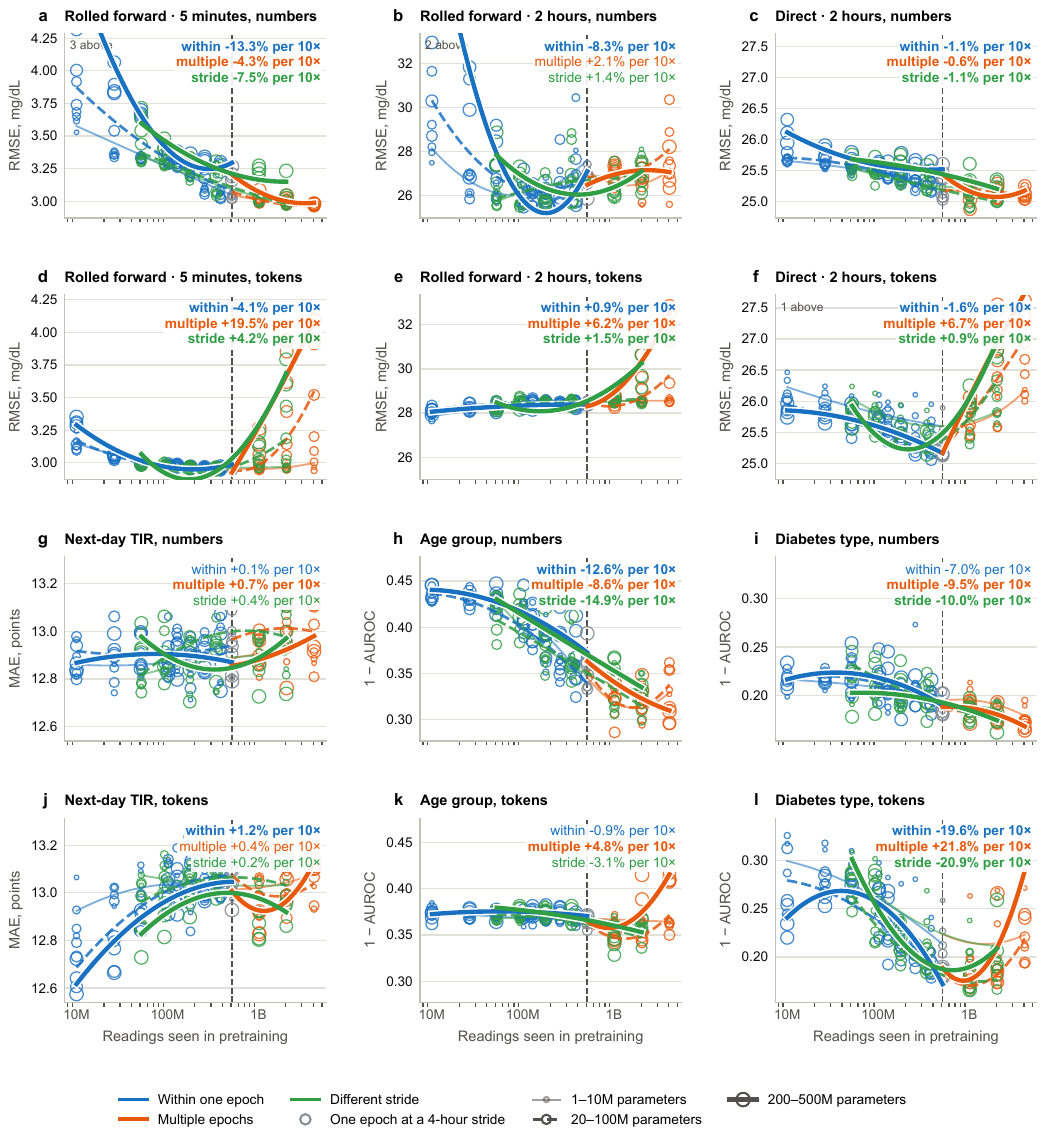}
\caption{\textbf{Using the Same Patients Again: More Epochs or a Finer Stride.} Error against readings seen in pretraining; 300 patients (Methods). a to f, the forecast, rolled forward at 5 minutes and 2 hours and direct at 2 hours; g to l, next-day time in range, age group and diabetes type. Upper row of each pair, numbers; lower row, tokens. Marks as in Fig. 2; grey dashed line, one epoch at a 4-hour stride. Coloured lines, a smoother per way of adding readings and size band, thin to thick from 1M to 500M parameters. Corners, change in error per tenfold more readings seen; bold, the 95\% interval excluded zero (Methods).}
\label{fig:q02}
\end{figure}

In rolled-forward forecasts, reusing the same readings did not replace new ones (Fig. \ref{fig:q02} and Extended Data Table 4). We compared new readings within one epoch with two ways of reusing readings. One was more epochs over the same windows (up to 8). The other was a finer stride, which starts windows closer together (down to 1 hour). For the 5-minute rolled-forward forecast of number models, new readings lowered the error by 13.3\% (model interval -16.3 to -10.9). More epochs lowered it by 4.3\% (-6.1 to -2.7) and a finer stride by 7.5\% (-8.3 to -6.7). For token models, more epochs raised the 5-minute error by 19.5\% (+10.2 to +31.1). For the 2-hour rolled-forward forecast of number models, the intervals for more epochs (+2.1\%, -1.4 to +6.1) and for a finer stride (+1.4\%, -0.1 to +3.0) included zero.

For some direct forecasts and downstream predictions, estimated changes from reuse were close to those from new readings. At 2 hours, new readings and a finer stride both lowered the error of number models by an estimated 1.1\% (patient intervals -1.4 to -0.8 and -1.3 to -0.8). More epochs lowered it by 0.6\% (-0.8 to -0.3). But for token models, more epochs raised the 2-hour error by 6.7\% (+6.1 to +7.4) and a finer stride by 0.9\% (+0.5 to +1.2). For age-group prediction in number models, a finer stride lowered the error by 14.9\% (patient interval -20.3 to -9.2), against 12.6\% for new readings. For diabetes-type prediction in token models, it lowered the error by 20.9\% (-28.2 to -13.4), against 19.6\%. For diabetes-type prediction in number models, more epochs lowered the error by 9.5\% (-15.3 to -3.9), against 7.0\% for new readings (-14.0 to +0.2).

\subsection{Models generalize less well to Test-OD patients}
\begin{figure}[!tp]
\centering
\includegraphics[width=\linewidth,height=.8\textheight,keepaspectratio]{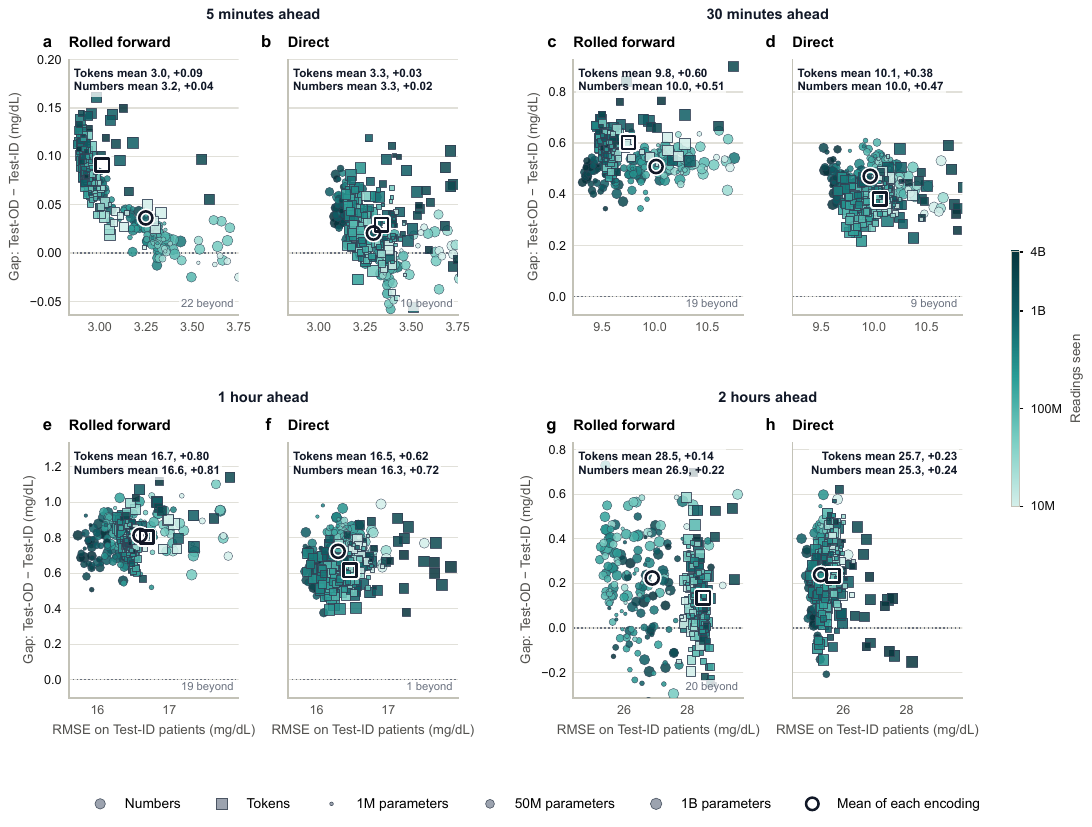}
\caption{\textbf{Test-OD Gap Against Accuracy, Rolled Forward and Direct.} Gap between Test-OD and Test-ID patients against error on Test-ID patients; 364 models, 300 patients (Methods). a, c, e, g, rolled forward; b, d, f, h, direct, a small MLP per horizon; 5 minutes (a, b) to 2 hours (g, h) ahead. x, root mean squared error (RMSE) on the 240 Test-ID patients; y, RMSE on the 60 Test-OD patients minus that on Test-ID patients. Circles, numbers; squares, tokens; area, model size; colour, readings seen. Open black marks, the mean of each encoding; dotted line, no gap. The two panels of a horizon share both axes.}
\label{fig:q06}
\end{figure}

Models generalized less well to Test-OD patients than to Test-ID patients (Fig. \ref{fig:q06}). Most models had more error on Test-OD patients than on Test-ID patients at every horizon, but the gap was small at 5 minutes. We measured the gap as error on 60 Test-OD patients minus error on 240 Test-ID patients' held-out days. In the direct forecast, the average gap for number models was +0.02 mg/dL at 5 minutes, +0.47 at 30 minutes, +0.72 at 1 hour and +0.24 at 2 hours. For token models, the average gap was +0.03 mg/dL at 5 minutes and +0.38 at 30 minutes. It was +0.62 at 1 hour and +0.23 at 2 hours. Of the 364 models, 274 were worse on Test-OD patients at every horizon in the direct forecast, and 282 were worse in the rolled-forward forecast.

Scale did not close this gap in general. More readings seen narrowed the gap for number models but widened it for token models. A larger model also widened it. In the rolled-forward forecast, ten times more parameters widened the 2-hour gap by 0.06 mg/dL over all 364 models (95\% interval +0.04 to +0.10). Ten times more readings seen changed it by -0.02 (-0.08 to +0.03). Ten times more readings seen narrowed the rolled-forward 2-hour gap for number models by 0.11 mg/dL (-0.20 to -0.03) and widened it for token models by 0.07 (+0.01 to +0.12). We therefore suggest testing on patients outside pretraining, like Test-OD, rather than relying on scale to close the gap.

\subsection{Which encoding works better depends on the horizon}
Token models gained less from new readings than number models up to 1 hour, and their rolled-forward 2-hour error rose (Fig. \ref{fig:forecast}). In the direct forecast, ten times more new readings lowered the 5-minute error by 2.1\% for token models (patient interval -2.6 to -1.6) and by 7.4\% for number models (-8.7 to -6.2). At 2 hours, the corresponding falls were 1.6\% (-2.0 to -1.2) and 1.1\% (-1.4 to -0.8). At 30 minutes and 1 hour, the direct-forecast gains of token models were 2.1\% (-2.5 to -1.7) and 1.9\% (-2.3 to -1.5). For number models, they were 3.6\% (-4.2 to -2.9) and 2.3\% (-2.7 to -1.9). In the rolled-forward forecast, token models’ 5-minute error fell by 4.1\% (model interval -4.9 to -3.1). Their 2-hour error rose by 0.9\% (+0.7 to +1.2).

The better encoding depended on the horizon and on whether the forecast was direct or rolled forward. The effect of scale also differed by encoding. We matched 182 pairs of number and token models on size, epochs and stride. Number models had the lower rolled-forward 2-hour error in 161 pairs but the lower 5-minute error in only 24 (Extended Data Fig. 1). In the direct forecast, number models had the lower 2-hour error in 139 of the same pairs and the lower 5-minute error in 93. Among models that saw from 100 million readings to one full epoch, token models had the lower median 5-minute error both rolled forward (3.0 against 3.3 mg/dL) and direct (3.2 against 3.3) (Fig. \ref{fig:forecast}). More epochs lowered the 5-minute rolled-forward error of number models but raised that of token models. We suggest choosing the encoding for the horizon the model will serve.

%% file: sections/t03_discussion.tex
\section{Discussion}
Scaling laws did not generalize across tasks in glucose foundation models. The gain from more new readings or a larger model depended on the horizon and the task. In the rolled-forward forecast, ten times more new readings lowered the error of number models by 13.3\% at the 5-minute horizon but by only 8.3\% at the 2-hour horizon. In the direct forecast, ten times more new readings lowered the error of number models by 7.4\% at 5 minutes but by only 1.1\% at 2 hours. In downstream predictions, more new readings improved age-group prediction in number models and diabetes-type prediction in token models. Gender prediction showed no clear gain. The next day's range predictions did not improve, and more new readings raised the error for time in range and time above range in token models. A larger model raised the error more often than it lowered it. Reusing the same readings fell short of new readings for rolled-forward forecasts but gave similar estimates for the direct 2-hour forecast and some downstream predictions.

Test-OD patients had slightly higher error than Test-ID patients. A larger model widened the rolled-forward gap at 2 hours (+0.06 mg/dL for ten times more parameters). More readings seen narrowed this gap for number models but widened it for token models. The better encoding depended on the horizon and on whether the forecast was direct or rolled forward. Number models had lower rolled-forward 2-hour error in 161 of 182 matched pairs but lower 5-minute error in only 24.

Longer-horizon gains may fade because 24 hours of glucose readings do not provide the full context \cite{Luo_2026}. These readings hold most of what is needed to forecast the next 5 minutes. Over the next 2 hours, glucose also moves with meals \cite{Zecchin_2012}, insulin and exercise \cite{Luo_2026}, which a continuous glucose monitor does not record. A model cannot directly use events it never sees, however large it is or however many readings it sees. One check would add recorded meals and insulin to the input and test whether the 2-hour gain returns. These events are naturally sparse: about three meals a day against 288 glucose readings. These records depend on patient logs that are often incomplete, making them hard to collect at scale. Our largest models may have raised error because they saw too few readings for their size. Compute-optimal language models are trained on about 20 tokens per parameter \cite{hoffmann2022trainingcomputeoptimallargelanguage}. If one reading counts as one token, our 1-billion-parameter models saw about 0.5 readings per parameter in one epoch. This may explain why new readings lowered the error more often than a larger model did.

Earlier glucose foundation models showed their representations carry over to forecasting and patient-level tasks \cite{Lutsker_2026,Luo_2025,Lu_2025,muhammad2026cgmjepa,li2026glucofm} (Extended Data Table 1). A GluFormer version given dietary data predicted glucose responses to food \cite{Lutsker_2026}, the same kind of test as adding recorded meals. Outside glucose, wearable sensor models improved with scale, but the gains slowed \cite{narayanswamy2024scalingwearablefoundationmodels}. Electrocardiogram models do not always gain from a larger model or more data \cite{li2026electrocardiogrammodelsscale}, and single-cell models plateau after a fraction of the data \cite{DenAdel_2026}. Our glucose models resembled electrocardiogram and single-cell models: scale helped only some tasks. Language studies found that a few epochs of repeated data do little harm \cite{Muennighoff_2023}. They also found that repeating a small part of the data can hurt far more than expected \cite{hernandez2022scalinglawsinterpretabilitylearning}. Our token models also did worse with repetition: more epochs raised their 5-minute rolled-forward error by 19.5\%. Our number models gained a little.

This study has limitations. First, our results may not hold beyond 57.5 million unique readings from 2,660 patients in two sources on one device platform and up to 511 million readings seen within one epoch at the 4-hour stride. Second, our largest models were likely undertrained, so training them on more data could give different results. Third, all models shared one design: a decoder-only transformer with one reading per position, predicting the next reading. We did not test patching, multi-token prediction or other loss functions, which could matter as much as scale. Last, data limitations prevented testing clinical outcomes such as HbA1c, diabetes complications or death. Testing them will need glucose data linked to long-term clinical follow-up.

Within the range tested, adding new readings lowered the error more often than making the model larger. Error on patients outside pretraining should be measured directly rather than assumed to fall with scale. Future work could test whether adding events that move glucose, including more varied patients or fine-tuning changes where scale helps. Scaling laws are usually fitted on the pretraining loss \cite{kaplan2020scalinglawsneurallanguage,hoffmann2022trainingcomputeoptimallargelanguage}. Our results did not follow one curve across tasks, so gains from scale should first be checked on the glucose model's intended task.

%% file: sections/t04_methods.tex
\section{Methods}

\subsection{Data}
We pretrained on 2,660 patients from two sources (1,788 from Welldoc and 872 from AI-READI \cite{AIREADI_2024,AIREADI_Marker_2024}), all people who wore continuous glucose monitors (CGMs). The corpus is divided into 28,218 segments, each a stretch of at least 24 hours of wear in which no gap is longer than three readings. Gaps of up to three readings were filled by linear interpolation. Unique readings count each 5-minute reading once, even when several training windows contain it. One pass over the training windows covers 57,490,704 unique readings at 5-minute intervals. The windows are 48 hours each and start every 4 hours, as defined below. We count one year of wear as 105,120 readings, so these 57,490,704 readings are 547 patient-years.

After pretraining, we scored every model on the FairGlucose data \cite{luo2026fairglucose}, which include 300 patients. Of these, 240 patients were also in pretraining (the in-distribution, or Test-ID, patients). The days we evaluated for them were held out of pretraining. The other 60 patients were never in pretraining (the out-of-distribution, or Test-OD, patients).

We scored each model on rows. A row is one observation time (00:00, 06:00, 12:00 or 18:00) with the 24 hours of readings before it and the 24 hours after it. The first 2 hours after the observation time are the forecast target. Each Test-ID patient contributes 15 days of rows to a training split. Each Test-ID patient also contributes 2 days to a validation split, used only for the MLPs.

For the 240 patients included in pretraining, we used 3 held-out days per patient for Test-ID. For the 60 patients excluded from pretraining, we used 12 days per patient for Test-OD. We evaluated predictions at 00:00, 06:00, 12:00 and 18:00 each day, giving four rows per patient-day. Each test set therefore contained 2,880 rows.

\subsection{Two input encodings}
We encoded glucose in one of two ways, numbers or tokens. In both, one reading fills one input position. With numbers, each reading is a value from 0 to 400 mg/dL (higher readings were set to 400), divided by 400 before the input layer. We trained each numbers model to regress the next reading, and computed the mean squared error after scaling the prediction back to mg/dL. With tokens, each reading is one symbol in a vocabulary of 401, and we trained the model with cross-entropy to predict the next symbol. Token ids 0 to 10 are reserved for padding and other special symbols, so each glucose value from 11 to 400 mg/dL is its own token. In both encodings, we counted readings below 11 mg/dL as missing and left them out of the loss.

\subsection{Model sizes and configurations}
All models are decoder-only transformers configured from the Qwen2.5 template \cite{qwen2025qwen25technicalreport}, and we trained their weights from scratch on glucose. We used 12 sizes: 1, 2, 5, 10, 20, 50, 100, 200, 300, 500, 750 million and 1 billion parameters. Over this range, the hidden size grows from 128 to 1,792 and the depth from 4 to 20 layers. All models use attention heads of 64 dimensions, rotary position embeddings and tied input and output embeddings. Every model reads a context of up to 576 readings. In all, we report 364 model settings, 182 with glucose as numbers and 182 as tokens. Of these, 24 are the one-epoch settings of the size sweep and 340 come from the three ways of adding data described below.

Training used AdamW \cite{loshchilov2019decoupledweightdecayregularization} with a second moment decay of 0.95 and weight decay of 0.1. We clipped gradients at 1.0 and used a cosine schedule with 5\% warmup. The learning rate fell with size, from 0.0008 at 1 million parameters to 0.0001 at 1 billion. Each model trained on one GPU. We used 32 sequences per step up to 50 million parameters, 64 from 100 to 500 million and 128 at 750 million and above. The 1-billion numbers model was the exception, with 64 sequences per step and two gradient accumulation steps. The learning rates and batch sizes were carried over unchanged from an earlier size sweep of the same models, and we did not tune them again for each amount of data.

We trained each of the 24 settings of the size sweep three times at one epoch. The exception is the 750-million numbers model, which has one trained model. Each setting counts once among the 364 settings, however many times it was trained. We fitted the MLPs described below on the first training of each setting only. The repeats enter only through the averaged rolled-forward and pretraining scores. Every training used seed 42, so the repeats are same-seed technical repeats and do not show how results vary across seeds.

\subsection{Pretraining}
Each training window contains 576 readings (48 hours), and windows start 4 hours apart (the stride). One pass gives 887,325 windows and 511.1 million readings seen. One epoch is one pass over all of these windows. Each window is built around one observation time inside one segment. Where a window runs past the segment's edge, the padded readings are left out of the loss.

Using the same 24 settings trained for one epoch at the 4-hour stride as a reference, we varied the readings seen in pretraining in three ways. Each way covers 10 sizes from 1 to 500 million parameters and both encodings. Below one epoch, we stopped each model after a fraction of an epoch (0.02, 0.05, 0.1, 0.2, 0.25, 0.35, 0.5 or 0.75), giving 160 models. We scaled the warmup and the cosine schedule to that shorter run. With more epochs, a model went through all the windows 2, 4 or 8 times (60 models). With a different stride, a model made one pass over windows that start every 48, 24, 12, 6, 2 or 1 hours instead of every 4 hours (120 models). The 2-hour and 1-hour strides see more readings and the longer strides see fewer.

Below one epoch, each model saw its share of the windows in a random order drawn with seed 42. All 160 models below one epoch drew their windows at random from all 2,660 patients. Of these, 112 replace earlier trainings. The earlier trainings took their windows from the start of a file sorted by patient, so they saw only the first patients. For each dataset, we counted four things: readings seen, unique readings, patients and unique patient-years. Readings seen are the training windows times 576, with repeats, and unique readings count each 5-minute reading once. The datasets range from 10.2 million to 4,088.8 million readings seen. Their unique readings range from 9.3 to 58.0 million.

The logs of the 112 retrained models below one epoch and of the 24 one-epoch trainings record a single NVIDIA GeForce RTX 4090 GPU. The logs of the other trainings do not record which GPU was used, but every training configuration sets bfloat16 arithmetic. The models were saved with Transformers 5.2 or 5.9, and we did not record the PyTorch version at training time. The 112 retrained models below one epoch took 103.8 GPU hours in all, and the 1-billion numbers model at one epoch took 13.0 hours. We did not record the hours of the more-epochs and stride trainings.

\subsection{Evaluation on 300 patients}
We scored every model on three sets: the 300 FairGlucose patients, the 60 Test-OD patients and the 240 Test-ID patients, whose scored days were held out of pretraining. We gave each model the 288 readings up to and including the observation time, then rolled it forward 24 steps and fed each prediction back as input. The target is the next 24 readings, or 2 hours, as in FairGlucose. A numbers model predicts a value in mg/dL at each step, and a token model picks the most likely symbol at each step. Before scoring a model, we checked three things: that every target reading was real, that no context reading was missing and that all models were scored on the same windows and target readings. We scored the rolled-forward and direct forecasts on the same windows, 2,880 from the Test-OD patients and 2,880 from the Test-ID patients.

For both rolled-forward and direct forecasts, we take the root mean squared error (RMSE) over a window's readings up to a horizon and average it across windows. We call this the error up to that horizon. Error at a step is the RMSE over windows at that step alone. The joint fit of model size and data (described below) uses the error at a step. We report 1, 6, 12 and 24 steps, or 5 minutes, 30 minutes, 1 hour and 2 hours. At 5 minutes, the RMSE within a window reduces to the absolute error of one reading. At each horizon, the forecast error on all 300 patients is the mean of the Test-ID and Test-OD scores. Both groups have the same number of windows, so each carries half the weight.

\subsection{MLPs for each horizon and task}
To measure what a frozen model has learned, we fitted a small multilayer perceptron (MLP) for each prediction target on its saved hidden states, leaving its weights unchanged. The state is the last-layer hidden vector at the observation time, computed from the 288 readings up to and including it. It has 128 to 1,792 values, depending on model size. We fitted MLPs on all 364 model settings. These are 24 at one epoch (one per size and encoding), 120 from the stride sweep and 220 from the sweeps below one epoch plus the sweeps with more epochs.

For the direct forecast, each horizon of 1, 6, 12 and 24 readings has its own MLP. Each is trained, stopped and scored only on the target readings up to that horizon. We left out a row if under 70\% of its 24 target readings were real or if its last reading was missing, for fitting and test rows alike. The windows scored on each test set also needed a complete context and complete targets (as described under scoring). Each direct-forecast MLP learns the change from the last reading, trained with a squared error loss over the real readings. The baseline with no model copies the last reading across the horizon.

We made six downstream predictions, each with its own MLP. Three are shares of the next day (the 24 hours after the observation time) spent below 70, from 70 to 180 and above 180 mg/dL. We computed each share from real readings only. We left a row out when under 70\% of the next day or under 70\% of the 24 hours before the observation time had real readings. The MLP for each share outputs two values, one for that share and one for the rest of the day. We add these outputs to the log probabilities of the input day's share and its complement, then apply a softmax to obtain the predicted share. We scored each share by mean absolute error in percentage points, against a baseline that copies the input day's share.

The other three downstream predictions are patient traits. Each trait uses an MLP classifier on the state: age group (18 to 39, 40 to 64 and 65 and over), gender (female and male) and diabetes type (type 1 and type 2). We averaged each patient's probabilities over their windows. We then scored each classifier by the area under the receiver operating characteristic curve (AUROC) over the 300 test patients, both Test-ID and Test-OD. For age group, we took the mean of the three one-against-rest AUROC values. For all three traits, we report 1 minus AUROC, so lower is better and chance is 0.5.

We trained every MLP with AdamW at a learning rate of 0.001 and with batches of 512 rows. Training ran for up to 200 passes over the rows and stopped after 10 passes without a gain on the 24 patients held out for selection (defined below). We standardized the states using the mean and standard deviation of the rows used for fitting. Each MLP then passes the standardized states through layer normalization, one hidden layer of 256 units with GELU activation and dropout of 0.1, and an output layer. We chose weight decay from 0, 0.1, 1 and 10 on the first seed, then refitted the MLP with 3 seeds at that value and averaged the predictions.

We followed the FairGlucose split. We fitted each MLP on the training and validation days of 216 of the 240 Test-ID patients and chose its weight decay and stopping point on the other 24. All 240 Test-ID patients remain in the Test-ID set, scored on their held-out days. For the Test-ID patients, the 4-hour-stride pretraining set holds windows from their training days and none from their 3 test days. We checked this by patient and time. The Test-OD patients were never used in pretraining or fitting.

\subsection{Fits, intervals and group comparisons}
We measured the effect of scale as the percent change in error for each tenfold increase in a factor. We did this for four factors (parameters, new readings, repeated readings and stride), for every horizon, task and encoding. Writing $L$ for the error and $x$ for the factor, we took $b$ as the slope of $\ln L$ on $\log_{10} x$ and report the percent change per tenfold as $100\,(e^{b}-1)$. For the rolled-forward and pretraining scores, we averaged scores across the available trainings of each size-sweep setting into one point on each test set before every analysis. The MLPs come from the first training alone. So each of the 364 model settings contributes at most one point to each analysis.

For parameters, we used the models at one epoch and a 4-hour stride, with the number of parameters as the factor. For new readings (data not seen before), we used the models up to one epoch. For repeated readings (the same readings again), we used the models from one epoch up. For stride, we used the stride-sweep models plus the one-epoch model, with readings seen as the factor. In the three data fits, we gave each model size its own intercept, so each slope compares models of the same size.

To compare the two encodings, we matched each numbers model with the token model of the same size, epochs and stride, giving 182 pairs. We compared the pairs on all 300 test patients for both rolled-forward and direct forecasts. We define the gap of each model as $\Delta = L_{\mathrm{OD}} - L_{\mathrm{ID}}$, the error on the 60 Test-OD patients minus the error on the 240 Test-ID patients. We say a model is worse on Test-OD patients when its error on Test-OD patients exceeds its error on Test-ID patients at all four horizons. The rolled-forward gaps used the same 2,880 windows per test set as the direct forecasts. Over all models, we regressed the gap of the rolled-forward forecast on log10 parameters, log10 readings seen and encoding. We repeated this within each encoding without the encoding term. The intervals of both regressions come from 2,000 resamples of the models.

For each slope, the model interval is the 2.5th to 97.5th percentile of 1,000 resamples of the models, drawn with replacement within each fit. The interval reflects variation across the models we trained. It does not show how the slope would change with other patients. We also report a patient interval for the direct forecasts and downstream predictions. It comes from 1,000 simple resamples of the 300 patients, drawn without splitting them into Test-ID and Test-OD groups. Each resample of patients is the same for every model.

For each patient resample, we recomputed each model's error and fitted the slopes again. As a check, we rebuilt each direct-forecast and downstream-prediction error from per-patient scores, for every task and horizon. The rebuilt errors matched the saved scores within 0.1\%. We did not resample patients for the rolled-forward forecast, so its interval is over models only.

Wherever we had a patient interval, we used it to judge whether a change's 95\% interval excluded zero. Figure 3 shows these changes in 28 rows, 14 for each encoding: four horizons scored as rolled-forward forecasts, the same four as direct forecasts, and six downstream predictions. When we count the rows in which a factor lowered or raised error, we count only rows whose 95\% interval excluded zero. We made no correction for the 28 rows compared, so in a few of them the 95\% interval could exclude zero by chance. Each median or mean in the Results covers either the numbers models or the token models. It includes only models whose readings seen fall in the range stated beside it. A median gap is the median over models of each model's gap.

The joint fit and the data law used the 240 Test-ID patients instead of all 300. Their scored days were held out of pretraining. For the route comparison, which compares the three ways of adding data, we fitted error on readings seen within each encoding and way, from 50 million to 2.1 billion readings seen. The ranges for each way were 0.1 to 1 epoch for fractions of an epoch, 1 to 4 epochs for more epochs, and strides from 48 hours down to 1 hour. For the route comparison, the percent change is the mean slope over model sizes, and its interval comes from resampling the sizes.

In the joint fit, we modeled error as $L = E + A N^{-\alpha} + B D^{-\beta}$, the form used for language models \cite{hoffmann2022trainingcomputeoptimallargelanguage}. Here E is an offset, N is parameters and D is unique readings. We fitted it on models trained up to one epoch, separately for each encoding and each horizon step (1, 6, 12 and 24). We used one point per setting. The 12 one-epoch sizes and the 10 sizes at each of eight fractions of an epoch gave 92 points for numbers and 84 for tokens. The 84 for tokens come after we left out 8 token models of 300 million parameters, whose training settings did not match the rest. The slopes, the pair comparisons and the data law keep these models. We constrained α to 0–2, β to 0.01–2 and E to be non-negative, with no upper bound on E. We mark any fit that ends at a bound. The token fits at 5 and 30 minutes end at the upper bound of α, which is 2. Intervals come from 500 bootstrap resamples of the points.

We wrote the data law as $L = E + B D^{-\beta}$, where $E$ is an offset. When $\beta$ is positive, $E$ is also the floor the error approaches as $D$ grows without limit. Here $D$ is the number of readings seen in millions, unlike the joint fit, which uses unique readings. We fitted it with $\beta$ bounded from -2 to 2. We fitted the law separately below and above one epoch. Both fits are constrained to pass through the same one-epoch point at the 4-hour stride. Both fits use a soft-L1 loss, which gives large misses less weight than a squared loss would. For a miss $r$, the loss is $2(\sqrt{1+(r/s)^2}-1)$, with $s$ equal to 2\% of the median error of the fitted points.

To test prediction, we fitted the same functional form with D as readings seen, separately for each encoding and horizon, bounding E from zero to the lowest error among the fitted models. We fitted it on the models trained on 2\%, 5\%, 10\% and 20\% of one epoch, which is about 10 to 102 million readings seen. We left out the token 300M models as in the joint fit. We then predicted each size's error after one epoch (511 million readings seen). We did this for the rolled-forward forecast at 5 minutes, 30 minutes, 1 hour and 2 hours on all 300 test patients. The 95\% interval of each prediction comes from refitting the law on 1,000 resamples of the fitted models. The absolute percent error of a prediction is the absolute difference between the predicted and the measured error, divided by the measured error and multiplied by 100. We report the mean absolute percent error over model sizes for each encoding and horizon.

In the figures, each point is one model setting, and its error is the one defined above for its horizon or task. In Figures 2, 4 and 5, each line is a quadratic in the logarithm of the x axis, drawn as a guide for the eye. Each line is fitted to the models of one size band (1 to 10 million, 20 to 100 million and 200 million to 1 billion parameters). In Figure 5, each line is also fitted to the models of one way of adding readings. Where an axis is cut to keep the panel readable, the points beyond it are counted and the count is given for that panel. Bold values in Figures 4 and 5 and filled marks in Figure 3 are changes whose 95\% interval excluded zero, by the rule above.

\subsection{Ethics}
The Johns Hopkins University Institutional Review Board (IRB00447704) approved this secondary analysis of Welldoc records and waived consent because the records were de-identified before the research team received them. The FairGlucose evaluation data are drawn from the Welldoc records and fall under the IRB00447704 approval \cite{luo2026fairglucose}. The AI-READI data (version 2.0.0) were collected with informed consent under approval from the University of Washington Institutional Review Board (STUDY00016228). We used them under the AI-READI data license \cite{AIREADI_2024}.

\subsection{Data availability}
The Welldoc records are not publicly available because of patient privacy, and access can be requested under a data use agreement with Welldoc, Inc. The AI-READI data are available from FAIRhub to approved users under the AI-READI data license \cite{AIREADI_2024}.

\subsection{Code availability}
The training and analysis code will be made available to editors and reviewers through a private repository during peer review.

%% file: appendices/t21_extended-data.tex
\section{Extended Data}

\subsection{Extended Data Table 1 | Pretraining data of glucose foundation models}

\label{tab:extendeddatatable4}
\begin{center}
\begingroup
\linespread{1}\selectfont\footnotesize
\setlength{\tabcolsep}{3pt}
\begin{tabularx}{\linewidth}{>{\raggedright\arraybackslash\hyphenpenalty=10000}p{0.21\linewidth}>{\raggedright\arraybackslash\hyphenpenalty=10000}p{0.07\linewidth}>{\raggedright\arraybackslash\hyphenpenalty=10000}p{0.09\linewidth}>{\raggedright\arraybackslash\hyphenpenalty=10000}p{0.09\linewidth}>{\raggedright\arraybackslash\hyphenpenalty=10000}p{0.08\linewidth}>{\raggedright\arraybackslash\hyphenpenalty=10000}p{0.09\linewidth}>{\raggedright\arraybackslash\hyphenpenalty=10000}p{0.06\linewidth}>{\raggedright\arraybackslash\hyphenpenalty=10000}p{0.15\linewidth}}
\toprule
\textit{Model} & \textit{People} & \textit{CGM readings (millions)} & \textit{Interval} & \textit{Patient-years} & \textit{Parameters} & \textit{Sizes trained} & \textit{Scaled} \\
CGM-LSM\cite{Luo_2025}, Luo et al. 2025 & 531 & not reported & 5 min & not reported & ≈85M & 1 & none \\
GluFormer\cite{Lutsker_2026}, Lutsker et al. 2026 & 10,812 & >10 & 15 min & ≤415c & ≈134M & 1 & none \\
CGM-JEPA\cite{muhammad2026cgmjepa}, Muhammad et al. 2026 & 228 & 0.39 & 5 min & 3.7c & 0.52M\textsuperscript{g} & 1 & none \\
GlucoFM\cite{li2026glucofm}, Li et al. 2026 & 477 & 1.2c & 5 and 15 min & 12.5c & 0.72M & 1 & data (20–100\% of people) \\
CGMformer\cite{Lu_2025}, Lu et al. 2025 & 964 & 0.55c & not stated & 5.2c & not stated & several & model width \\
CGMformer\cite{Lu_2025} (real-world), Lu et al. 2025 & 58,847 & 377c & not stated & 3,588c & 0.8M to 10M & several & model size \\
\midrule
\multicolumn{8}{l}{\textbf{This study}} \\
Welldoc and AI-READI, 364 model settings & 2,660 & 57.5 & 5 min & 547 & 1M to 1B & 12 & size, data, epochs, stride \\
\bottomrule
\end{tabularx}
\endgroup
\end{center}

Each row describes a published glucose foundation model's pretraining data. People and readings measure data volume, interval is the time between readings, and patient-years is their duration. For GluFormer, ≤415 is the nominal maximum before exclusions. Parameters gives model size, sizes trained counts pretrained sizes, and scaled names what varied. A c marks values computed from reported days, hours or records, assuming 288 readings per day when no interval is given. The symbol ≈ marks parameters computed from layers and width, and g marks values from the GlucoFM paper's retraining. Not reported means the source gives no value.

\clearpage
\subsection{Extended Data Table 2 | Readings seen, patients and patient-time in each pretraining dataset}

\label{tab:extendeddatatable1}
\begin{center}
\begingroup
\linespread{1}\selectfont\footnotesize
\setlength{\tabcolsep}{3pt}
\begin{tabularx}{\linewidth}{>{\raggedright\arraybackslash\hyphenpenalty=10000}p{0.26\linewidth}>{\raggedright\arraybackslash\hyphenpenalty=10000}p{0.17\linewidth}>{\raggedright\arraybackslash\hyphenpenalty=10000}p{0.17\linewidth}>{\raggedright\arraybackslash\hyphenpenalty=10000}p{0.13\linewidth}>{\raggedright\arraybackslash\hyphenpenalty=10000}p{0.17\linewidth}}
\toprule
\textit{Pretraining data} & \textit{Readings seen (millions)} & \textit{Unique readings (millions)} & \textit{Patients} & \textit{Unique patient-years} \\
\midrule
\multicolumn{5}{l}{\textbf{Within one epoch, random sample}} \\
0.02 epoch & 10.2 & 9.3 & 2,011 & 88.5 \\
0.05 epoch & 25.6 & 20.2 & 2,376 & 192.6 \\
0.1 epoch & 51.1 & 32.7 & 2,547 & 311.4 \\
0.2 epoch & 102.2 & 45.4 & 2,633 & 432.0 \\
0.25 epoch & 127.8 & 48.5 & 2,639 & 461.8 \\
0.35 epoch & 178.9 & 52.0 & 2,646 & 494.8 \\
0.5 epoch & 255.5 & 54.5 & 2,652 & 518.7 \\
0.75 epoch & 383.3 & 56.5 & 2,657 & 537.3 \\
1 epoch* & 511.1 & 57.5 & 2,660 & 546.9 \\
\midrule
\multicolumn{5}{l}{\textbf{Multiple epochs}} \\
1 epoch* & 511.1 & 57.5 & 2,660 & 546.9 \\
2 epochs & 1,022.2 & 57.5 & 2,660 & 546.9 \\
4 epochs & 2,044.4 & 57.5 & 2,660 & 546.9 \\
8 epochs & 4,088.8 & 57.5 & 2,660 & 546.9 \\
\midrule
\multicolumn{5}{l}{\textbf{One epoch, different strides}} \\
48 h stride & 51.6 & 51.6 & 2,660 & 491.1 \\
24 h stride & 92.4 & 54.3 & 2,660 & 516.7 \\
12 h stride & 175.8 & 56.1 & 2,660 & 534.0 \\
6 h stride & 343.3 & 57.1 & 2,660 & 543.5 \\
4 h stride* & 511.1 & 57.5 & 2,660 & 546.9 \\
2 h stride & 1,013.9 & 57.8 & 2,660 & 550.0 \\
1 h stride & 2,020.7 & 58.0 & 2,660 & 551.9 \\
\bottomrule
\end{tabularx}
\endgroup
\end{center}

Each row describes a pretraining dataset used for ten model sizes up to 500 million parameters. Readings seen includes repeats, unique readings counts each 5-minute reading once, and unique patient-years gives their duration. Patients counts people represented. Groups vary data through sampling within one pass (epoch), repeated passes or strides between training windows. Strides below 4 hours include readings missed at a 4-hour stride, increasing unique counts. Rows marked * represent the same dataset: one epoch at a 4-hour stride.

\clearpage
\subsection{Extended Data Table 3 | Fitted scaling laws for each encoding and horizon}

\label{tab:extendeddatatable2}
\begin{center}
\begingroup
\linespread{1}\selectfont\footnotesize
\setlength{\tabcolsep}{3pt}
\begin{tabularx}{\linewidth}{>{\raggedright\arraybackslash\hyphenpenalty=10000}p{0.09\linewidth}>{\raggedright\arraybackslash\hyphenpenalty=10000}p{0.25\linewidth}>{\raggedright\arraybackslash\hyphenpenalty=10000}p{0.06\linewidth}>{\raggedright\arraybackslash\hyphenpenalty=10000}p{0.05\linewidth}>{\raggedright\arraybackslash\hyphenpenalty=10000}p{0.05\linewidth}>{\raggedright\arraybackslash\hyphenpenalty=10000}p{0.07\linewidth}>{\raggedright\arraybackslash\hyphenpenalty=10000}p{0.23\linewidth}>{\raggedright\arraybackslash\hyphenpenalty=10000}p{0.05\linewidth}}
\toprule
\multicolumn{8}{l}{\textbf{Joint fit, models up to one epoch, error at that step: $L = E + A N^{-\alpha} + B D^{-\beta}$}} \\
\textit{Encoding} & \textit{Horizon} & \textit{Points} & \textit{E} & \textit{α} & \textit{Data range} & \textit{β (95\% interval)} & \textit{R²} \\
Numbers & 5 minutes & 92 & 1.9 & <0.01 & 1.0 & 0.16 (0.08 to 1.28) & 0.57 \\
Numbers & 30 minutes & 92 & 18.8 & <0.01 & 3.6 & 0.88 (0.05 to 2.00) & 0.41 \\
Numbers & 1 hour & 92 & 32.0 & <0.01 & 6.2 & 1.58 (0.07 to 2.00) & 0.37 \\
Numbers & 2 hours & 92 & 46.4 & <0.01 & 11.1 & 2.00‡ (0.66 to 2.00) & 0.32 \\
Tokens & 5 minutes & 84 & 4.7 & 2.00‡ & 0.2 & 1.46 (0.91 to 1.96) & 0.83 \\
Tokens & 30 minutes & 84 & 19.8 & 2.00‡ & 0.7 & 1.69 (1.02 to 2.00) & 0.80 \\
Tokens & 1 hour & 84 & 34.2 & <0.01 & 0.2 & 2.00‡ (2.00 to 2.00) & 0.21 \\
Tokens & 2 hours & 84 & 36.8 & <0.01 & 0.0 & 1.95 (0.01 to 1.95) & 0.00 \\
\midrule
\multicolumn{8}{l}{\textbf{Data law either side of one epoch, error averaged up to that horizon: $L = E + B D^{-\beta}$}} \\
\textit{Encoding} & \textit{Horizon, range} & \textit{Points} & \textit{E} &  & \textit{B} & \textit{β (95\% interval)} & \textit{R²} \\
Numbers & 5 minutes, under 1 epoch & 130 & 2.3 &  & 2.08 & 0.15 (0.04 to 0.53) & 0.49 \\
Numbers & 5 minutes, past 1 epoch & 60 & 2.9 &  & 58.80 & 0.96 (0.14 to 1.28) & 0.22 \\
Numbers & 30 minutes, under 1 epoch & 130 & 7.5 &  & 4.67 & 0.10 (0.02 to 0.74) & 0.31 \\
Numbers & 30 minutes, past 1 epoch & 60 & 9.6 &  & 34.02 & 0.72 (0.03 to 0.98) & 0.35 \\
Numbers & 1 hour, under 1 epoch & 130 & 16.3 &  & 8.38 & 0.61 (0.37 to 0.79) & 0.28 \\
Numbers & 1 hour, past 1 epoch & 60 & 16.0 &  & 14.10 & 0.53 (0.01 to 0.75) & 0.22 \\
Numbers & 2 hours, under 1 epoch & 130 & 25.0 &  & 1.19 & -0.02 (-0.24 to 0.15) & -0.03 \\
Numbers & 2 hours, past 1 epoch & 60 & 25.1 &  & 1.02 & -0.03 (-0.17 to 0.10) & 0.02 \\
Tokens & 5 minutes, under 1 epoch & 130 & 2.9 &  & 0.67 & 0.57 (0.50 to 0.63) & 0.70 \\
Tokens & 5 minutes, past 1 epoch & 60 & 2.9 &  & <0.01 & -1.34 (-2.00 to -0.02) & 0.19 \\
Tokens & 30 minutes, under 1 epoch & 130 & 9.7 &  & 0.98 & 0.43 (0.35 to 0.55) & 0.62 \\
Tokens & 30 minutes, past 1 epoch & 60 & 9.7 &  & <0.01 & -1.21 (-1.99 to -0.01) & 0.16 \\
Tokens & 1 hour, under 1 epoch & 130 & 16.6 &  & 0.66 & 0.30 (0.22 to 0.45) & 0.48 \\
Tokens & 1 hour, past 1 epoch & 60 & 16.5 &  & <0.01 & -1.13 (-2.00 to -0.01) & 0.14 \\
Tokens & 2 hours, under 1 epoch & 130 & 0.0 &  & 27.33 & 0.00§ (0.00 to 0.00) & 0.40 \\
Tokens & 2 hours, past 1 epoch & 60 & 27.5 &  & 0.01 & -0.64 (-1.19 to -0.01) & 0.12 \\
\bottomrule
\end{tabularx}
\endgroup
\end{center}

L is error (mg/dL) on 240 Test-ID patients. N is parameters and D is unique readings. E is the fitted offset and data range is error removed by more data. The top fits up to one epoch using root mean squared error (RMSE) pooled over windows at each step. The bottom fits below and above one epoch separately, using mean per-window RMSE through each horizon (absolute error at 5 minutes) and D as readings seen (millions). Negative β means error increases with readings seen. Intervals are 95\%, resampling models. A ‡ marks α or β at ±2, and § marks E at its lower bound (E < 0.05) with |β| < 0.01.

\clearpage
\subsection{Extended Data Table 4 | Scaling laws by encoding and way of adding data}

\label{tab:extendeddatatable3}
\begin{center}
\begingroup
\linespread{1}\selectfont\footnotesize
\setlength{\tabcolsep}{3pt}
\begin{tabularx}{\linewidth}{>{\raggedright\arraybackslash\hyphenpenalty=10000}p{0.16\linewidth}>{\raggedright\arraybackslash\hyphenpenalty=10000}p{0.08\linewidth}>{\raggedright\arraybackslash\hyphenpenalty=10000}p{0.17\linewidth}>{\raggedright\arraybackslash\hyphenpenalty=10000}p{0.17\linewidth}>{\raggedright\arraybackslash\hyphenpenalty=10000}p{0.17\linewidth}>{\raggedright\arraybackslash\hyphenpenalty=10000}p{0.17\linewidth}}
\toprule
\multicolumn{6}{l}{\textbf{Percent change in error per tenfold more readings seen (95\% interval)}} \\
\textit{Fitted on only} & \textit{Encoding} & \textit{5 minutes} & \textit{30 minutes} & \textit{1 hour} & \textit{2 hours} \\
Within one epoch & Numbers & -7.4 (-8.0 to -6.8) & -6.4 (-7.0 to -5.7) & -3.7 (-5.5 to -1.8) & +0.5 (-3.4 to +4.6) \\
Multiple epochs & Numbers & -3.5 (-4.8 to -2.1) & -4.3 (-5.3 to -3.3) & -3.5 (-4.1 to -2.7) & -1.4 (-4.4 to +1.4) \\
Different strides & Numbers & -5.2 (-6.0 to -4.7) & -4.9 (-5.3 to -4.6) & -2.8 (-3.5 to -2.1) & +1.0 (-0.7 to +2.7) \\
Within one epoch & Tokens & -0.6 (-0.8 to -0.5) & -0.5 (-0.7 to -0.4) & -0.2 (-0.4 to 0.0) & +0.6 (+0.3 to +1.0) \\
Multiple epochs & Tokens & +17.7 (+6.9 to +31.2) & +13.5 (+4.3 to +24.7) & +9.9 (+2.6 to +18.3) & +4.5 (+0.7 to +9.5) \\
Different strides & Tokens & +4.9 (+1.6 to +8.3) & +3.7 (+1.0 to +6.8) & +2.7 (+0.8 to +5.2) & +1.5 (+0.5 to +2.7) \\
\midrule
\multicolumn{6}{l}{\textbf{Variation explained by the fitted law, R²}} \\
\textit{Fitted on only} & \textit{Encoding} & \textit{5 minutes} & \textit{30 minutes} & \textit{1 hour} & \textit{2 hours} \\
Within one epoch & Numbers & 0.56 & 0.62 & 0.36 & 0.00 \\
Multiple epochs & Numbers & 0.41 & 0.56 & 0.59 & 0.02 \\
Different strides & Numbers & 0.62 & 0.69 & 0.45 & 0.00 \\
Within one epoch & Tokens & 0.31 & 0.28 & 0.11 & 0.16 \\
Multiple epochs & Tokens & 0.19 & 0.11 & 0.10 & 0.11 \\
Different strides & Tokens & 0.33 & 0.20 & 0.18 & 0.11 \\
\bottomrule
\end{tabularx}
\endgroup
\end{center}

Each row fits one encoding (numbers or tokens) and one way of adding data, from 50M to 2.1B readings seen. Data vary through fractions of one pass (0.1–1 epoch), repeated passes (1–4 epochs) or window strides (48–1 hours). Error is mean per-window root mean squared error (RMSE) through each horizon on 240 Test-ID patients (Methods). The top gives the percent change in error per tenfold increase in readings seen, averaged over model sizes, with 95\% intervals from resampling sizes. The bottom gives R², the variation explained by the law, with negative values shown as 0. No model was retrained.

\clearpage
\subsection{Extended Data Fig. 1 | Forecast error for numbers and tokens}

\label{fig:q04}
\begin{center}
\begingroup
\includegraphics[width=\linewidth,height=.6\textheight,keepaspectratio]{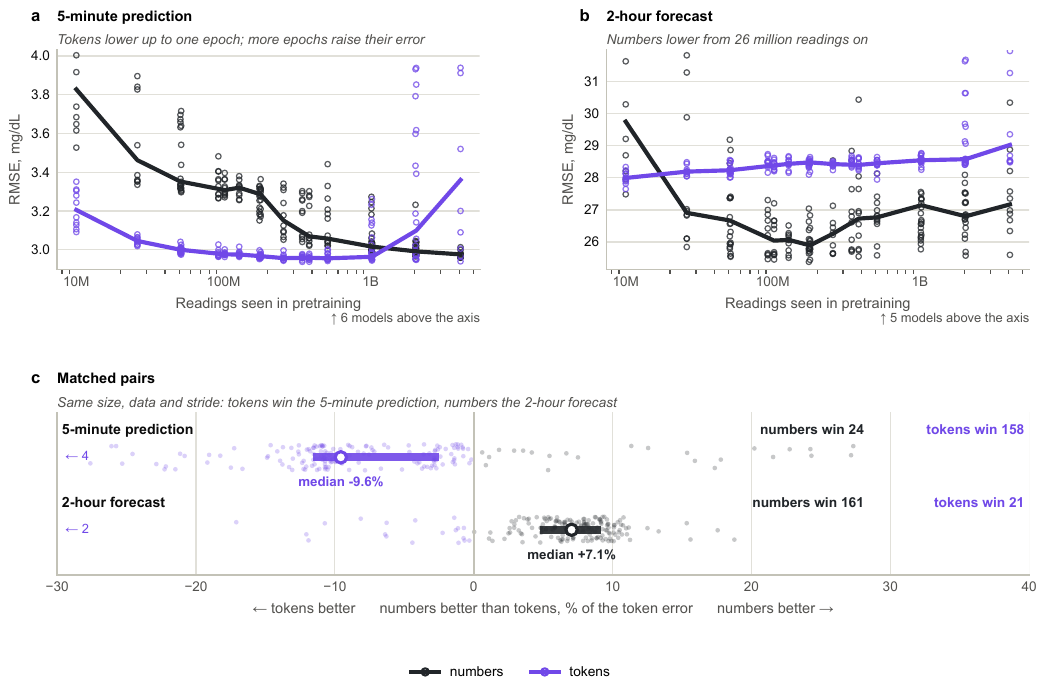}
\endgroup
\end{center}

Root mean squared error (RMSE) of forecasts using previous predictions, for 300 patients: numbers (black), tokens (violet). Panels a and b show 5-minute and 2-hour horizons against pretraining readings seen. Circles are models and lines are medians across ten sizes. Panel c compares 182 pairs matched on size, epochs and stride. Dots show the numbers model's advantage as a percentage of token error, coloured by the winner. The bar spans the middle half, coloured by the median winner, and white marks the median. Counts show wins and arrows count points beyond axes.